# Dual Deconvolution Filtering-aided Waveform Segmentation for Quantitative Fault Diagnosis

Hao Li, Zongyang Liu, Meng Liu, Jinyang Jiao, Ke Feng, *Senior Member, IEEE*, and Qing Ni

***Abstract*—Accurate quantitative fault diagnosis of rolling bearings remains challenging due to the discrete nature of conventional data-driven models, which are unable to capture the continuous evolution of damage and often lack interpretability. To overcome these limitations, this paper proposes an interpretable quantitative fault diagnosis method based on a time–frequency Dual Deconvolution Filtering–aided Waveform Segmentation ($D_2FWS$) using acoustic emission (AE) signals. Inspired by the sensitivity of the Gini index to cyclostationary fault impulses in rotating machinery, a differentiable SoftRank Gini index is theoretically developed to enhance model compatibility and interpretability. Two interpretable modules, including a time-domain deconvolution module maximizing the SoftRank Gini index and a frequency-domain deconvolution module maximizing the envelope spectrum SoftRank Gini index, are designed to achieve adaptive filtering and feature enhancement. Their complementary representations are fused through a dual-branch X-shaped segmentation network, trained under a hybrid constraint combining class-weighted Lovász–Softmax loss and unsupervised dual-branch consistency difference loss. By extracting and measuring double-impulse intervals, the proposed method constructs a fault fingerprint map that quantitatively reveals the bearing degradation process. Experimental results on both simulated and natural degradation experimental datasets verify the proposed method’s superior performance in terms of accuracy, robustness, and interpretability for continuous bearing health monitoring.**

## I. INTRODUCTION

WITH the advancement of modern industry, mechanical systems in fields such as rail transit, aerospace, marine engineering, and wind power generation are increasingly evolving toward larger scale, greater complexity, and higher integration. Concurrently, these systems are operating in increasingly harsh and variable service environments. During prolonged operation, structural degradation and performance deterioration are inevitable [1]. If faults are not detected and addressed in a timely manner, the consequences may range from equipment shutdowns and production halts to severe equipment damage, substantial economic losses, or even catastrophic accidents resulting in casualties. Bearings, as critical components of mechanical equipment, play a vital role in load support, power transmission, and motion conversion. They serve as foundational elements across a wide array of machinery and are among the most failure-prone parts. The operational condition of bearings has a direct impact on both the efficiency and safety of equipment operation [2, 3].

Fault diagnosis has received considerable research attention, with existing approaches broadly encompassing signal-analysis-based methods [4] and artificial-intelligence-based models [5, 6]. Recent advances in channel–frequency adaptive modeling have enabled informative patterns to be captured from different frequency components [7], while explainable collaborative learning has facilitated the joint preservation and interpretation of complementary feature interactions [8]. In fault diagnosis, such representation strategies are mainly employed to extract and integrate class-discriminative information distributed across multiple frequency bands for qualitative bearing health-state recognition. However, fault signals convey not only information regarding fault conditions and types but also crucial information regarding fault severity. Therefore, quantitative fault-severity assessment provides an essential basis for appropriate maintenance decision-making.

Signal processing-based quantitative analysis has increasingly come into the focus of researchers. Signal processing-based techniques for assessing bearing fault severity mainly include damage index-based analysis methods and double-impulse behaviour-based analysis methods [9]. The former indirectly estimates the fault size through the design of specific damage indicators. Yao et al. [10] defined a novel health index, termed key-spectrum entropy, to quantify the bearing degradation process, and proposed a dynamic fault detection and identification method based on a joint statistical alarm strategy using the updated health index and key spectrum. Ma et al. [11] applied an adaptive filtering method based on the fault impact strength gram to select the optimal frequency bands and assign different weights to the fault impact strength, enabling more accurate estimation of fault severity. Chen et al. [12] proposed a novel polynomial speed-normalized health index to more effectively characterize the quantitative degradation process of variable-speed wind turbine bearings under varying rotational speeds.

The latter approach, which focuses on damage size identification based on time-domain waveform features of

This work was support was supported by the National Natural Science Foundation of China under Grant 52575089. (*Corresponding author: Jinyang Jiao, Ke Feng*.)

H. Li are with Department of Computing, The Hong Kong Polytechnic University, Hong Kong SAR, China. (e-mail: buaalihao@buaa.edu.cn). Z. Liu is with Advanced Manufacturing Center, Ningbo Institute of Technology, Beihang University, Ningbo 315100, China. (e-mail: zoneliu@buaa.edu.cn). J. Jiao and M. Liu are with the School of Reliability and Systems Engineering, Beihang University, Beijing, 100191, China. (e-mail: jiaojinyang@buaa.edu.cn, jichengc@buaa.edu.cn). K. Feng is with State Key Laboratory for Manufacturing System Engineering, Xi’an Jiaotong University, Xi’an 710049, China. (e-mail: ke.feng@outlook.com.au). Q. Ni is with School of Artificial Intelligence, OPtics and ElectroNics, Northwestern Polytechnical University, Xi'an, 710068, China. (e-mail: qing.ni@outlook.com.au).

monitoring signals, mainly relies on the dual-impact response phenomenon of rolling bearings. When a defect emerges on the raceway of a rolling bearing, two impact pulses are generated as rolling elements enter and exit the damaged zone [13]. These pulses manifest in monitoring signals such as vibration and acoustic emission. Leveraging this prior knowledge, signal processing techniques are employed to extract the time interval between dual impacts from the fault signal. Subsequently, the fault size is quantitatively determined using bearing specification. Wu et al. [14] analyzed simulation signals from a nonlinear bearing dynamics model to reveal the relationship between vibration response and fault size, accurately identifying the vibration signatures of rolling elements entering and exiting the fault zone by incorporating contact force variations and theoretical passage times. Luo et al. [15] developed a vibration energy–based feature representation method that captures ball–defect interactions and identifies critical impact instants, with validation under varying operating speeds and defect scales. Jin et al. [16] utilized a quantitative double-pulse model to examine how inner race defect-induced dual impacts influence the vibration responses of a cracked rotor system under varying speeds, crack depths, and spalling lengths. Although the above methods yield satisfactory results in quantitative bearing diagnosis, they require substantial expert knowledge for effective feature extraction. Cui et al. [9] designed a quantitative diagnosis method based on a digital twin model, using noise-free twin signals to characterize the fault features of the measured signal, and employing a cosine similarity-based recursive parameter optimization strategy for real-time model optimization, ultimately estimating bearing fault size from the optimized signal’s fault parameters. However, the aforementioned signal processing-based methods for quantitative bearing fault diagnosis face two main challenges: on the one hand, they rely heavily on prior expert knowledge, requiring skilled maintenance personnel for feature design or enhancement; on the other hand, many signal processing strategies involve iterative parameter tuning, resulting in low computational efficiency.

In light of this, data-driven methods for efficient quantitative fault diagnosis have attracted increasing attention from researchers. Cui et al. [17] designed an improved deep deterministic policy gradient algorithm incorporating ResNet within an actor-critic architecture, achieving accurate bearing quantitative fault identification under imbalanced data and variable load conditions. Li et al. [18] proposed a filter-guided spectrogram wavelet network that simultaneously extracts low-pass and band-pass features to mitigate over-smoothing caused by long-range low-pass filtering, enabling interpretable identification of four wear severity levels of a solenoid valve spool. Li et al. [19] proposed a heterogeneous signal embedding module that unifies multimodal features into a shared representation, facilitating integration with existing intelligent diagnosis frameworks and enabling effective quantitative fault analysis. To address the impact of rotational speed on fault severity estimation in industrial settings, Yu et al. [20] proposed a neural network that uses a speed discriminator to align features across speeds and a severity classifier to categorize damage levels. However, existing data-driven methods for quantitative fault diagnosis are typically limited to identifying discrete damage levels present in the training set, making them inadequate for handling the continuous nature of real-world damage evolution. Although the methods above have achieved significant improvements in diagnosis accuracy, current data-driven approaches to quantitative fault diagnosis remain limited to identifying discrete damage levels seen during training. As a result, they struggle to address the continuous nature of damage evolution and fail to provide precise indications of the actual bearing defect size. Moreover, these methods often lack interpretability, making it difficult for maintenance personnel to effectively participate in the decision-making process.

To overcome the aforementioned challenges, this study exploits the intrinsic advantages of acoustic emission (AE) signals, specifically their high signal to noise ratio and adaptability to a wide range of rotational speeds, compared with conventional vibration signals [21], and proposes a novel time-frequency **D**ual **D**econvolution **F**iltering-aided **W**aveform **S**egmentation ($D_2$FWS) for bearing quantitative fault diagnosis. Unlike conventional intelligent diagnosis methods that are limited to classifying discrete damage levels observed during training on a sample-wise basis, the proposed $D_2$FWS aims to accurately segment fault-induced impact components within AE signals, thereby enabling a more comprehensive understanding of the monitored signal. Based on the extracted double-impulse features, the defect size is quantitatively inferred through precise estimation of the time interval between consecutive fault-induced impacts, visualized in Fig. 1. Specifically, to address the strong susceptibility of AE signals to multiple sources of interference and noise, this study draws inspiration from the sensitivity of the Gini index to cyclostationary fault impulses in rotating machinery. A differentiable SoftRank Gini index is theoretically developed to improve both model compatibility and interpretability, and its theoretical relationship with the traditional Gini index, as well as its differentiability, is rigorously derived in the Appendix. Building upon this formulation, two interpretable deconvolution modules are designed: a time-domain deconvolution module that maximizes the SoftRank Gini index, and a frequency-domain deconvolution module that maximizes the SoftRank Gini index of the envelope spectrum. These modules effectively enhance fault-induced impulse components in AE signals while suppressing irrelevant noise. Furthermore, a dual-branch X-shaped segmentation network, equipped with a feature information fusion module, is introduced to adaptively integrate the complementary fault-related representations obtained from the two deconvolution branches. Additionally, based on the output of the dual-branch segmentation network, we combine a supervised class-weighted Lovász-Softmax segmentation constraint with an unsupervised dual-branch consistency difference constraint. This hybrid strategy mitigates learning biases caused by signal disturbances and enhances the model's ability to identify fault impulses. Finally, a fault fingerprint map is constructed to achieve a quantitative evaluation of bearing damage. Extensive simulation and experimental evaluations verify the proposed method’s effectiveness and advantages in quantitative fault diagnosis.

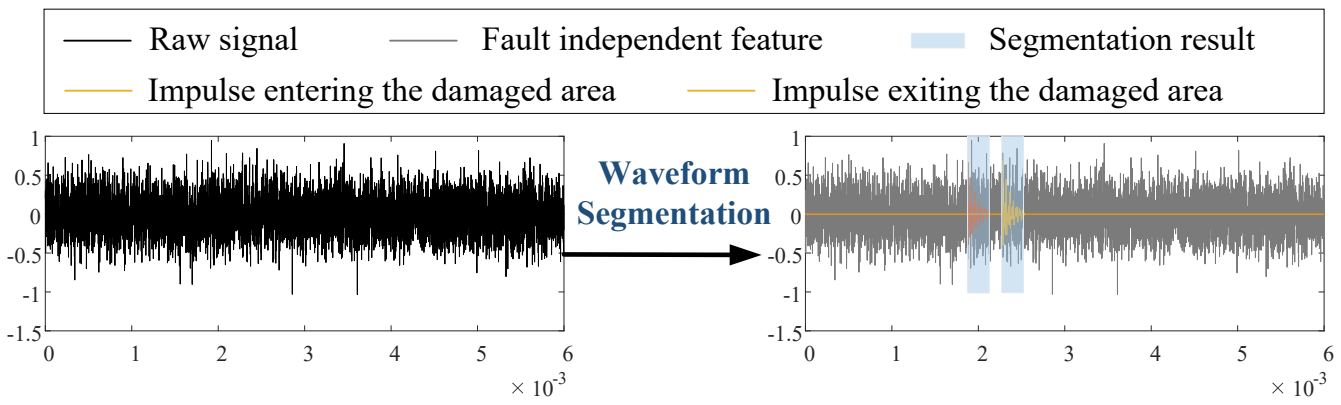

Fig. 1. Waveform segmentation diagram for quantitative fault diagnosis.

The primary contributions can be outlined as follows:

(1) A time-frequency dual targeted adaptive filtering information fusion-aided waveform segmentation model with ante- and post- interpretability is introduced for bearing quantitative fault diagnosis. As far as we are aware, this is the first study to explore this direction.

(2) A differentiable SoftRank Gini index is theoretically developed to improve both model compatibility and interpretability, and its theoretical relationship with the traditional Gini index, as well as its differentiability, is rigorously derived.

(3) A time-frequency dual targeted adaptive filtering network is designed by integrating time-domain maximum SoftRank Gini index deconvolution and frequency-domain maximum envelope spectrum SoftRank Gini index deconvolution into the neural network architecture. This design endows the model with a priori interpretability and enables adaptive enhancement of fault impulse information.

(4) A dual-branch, X-shaped segmentation module is developed to integrate complementary diagnosis features obtained via time-domain and frequency-domain targeted adaptive filtering.

The structure of this paper is as follows: Section II introduces the theoretical framework; Section III elaborates on the $D_2$FWS-based quantitative fault diagnosis methodology; Section IV reports case studies and corresponding analyses; and Section V draws the conclusions.

## II. THEORETICAL BASIS

### *A. Blind Deconvolution*

As the name suggests, blind deconvolution is essentially the "inverse process" of convolution. However, in the mechanical fault diagnosis community, the test system is commonly assumed to function as a black box, making it nearly impossible to accurately determine the transfer function between the fault source and the sensor. As a result, tracing fault information back through transfer function estimation is highly challenging. Current deconvolution methods instead aim to ‘recover’ fault information by applying inverse filtering techniques.

First, the measured signal is composed of various sources, including the impulsive component $g(t)$ generated by bearing faults, electromagnetic interference $e(t)$, and external white noise $n(t)$. These source signals travel through different transmission paths before reaching the sensor, a process that can be mathematically described as a convolution between each source signal and its corresponding transfer function. The resulting measured signal $x(t)$ is therefore a superposition of these convolutions:

$$x(t) = h_g(t) * g(t) + h_e(t) * e(t) + h_n(t) * n(t) \tag{1}$$

where $h_g(t)$, $h_e(t)$, and $h_n(t)$ denote the transfer functions for the fault impulse, electromagnetic interference, and white noise, respectively. the symbol $*$ denotes the convolution operation. Deconvolution methods aim to reverse this process by defining an appropriate objective and iteratively updating the filter coefficients so that the filtered signal progressively approximates the desired target. Essentially, this process constitutes a deconvolution operation.

$$y(t) = x(t) * f_k \tag{2}$$

In this expression, $f_k$ denotes the coefficients of the optimal FIR deconvolution filter, and $y(t)$ denotes the filtered signal. The ultimate goal of deconvolution is to recover the desired source signal, such as the impulsive signal generated by a bearing fault, i.e., $y(t) \approx g(t)$. This process aims to suppress irrelevant noise and transmission effects, thereby enhancing the fault-induced components embedded within the acquired signal.

### *B. Standard Gini Index*

The Gini Index (GI), introduced within economics, evaluates how wealth is distributed throughout a society. A GI of 0 indicates perfect equality, where everyone possesses the same amount of wealth, while a GI of 1 signifies extreme inequality, where all wealth is concentrated in the hands of a single individual. Therefore, GI has the characteristic of being sensitive to sparsity, that is, focusing on peak structures, and the most critical impact component in bearing fault signals is itself a sparse event, which is suitable for extracting impact-dominant fault signals such as rolling bearings [22].

For a data sequence $\mathbf{x} = [x_1, x_2, \cdots, x_N]$ of length $N$, its hard sorting operation (non-differentiable operation) is:

$$x_{(1)} \leq x_{(2)} \leq \cdots \leq x_{(N)} \tag{3}$$

Based on this, the lorentz curve construction can be formulated as follows:

$$L(k) = \left. \sum_{i=1}^{k} x_{(i)} \middle/ \sum_{i=1}^{N} x_i \right. \tag{4}$$

where $x_{(n)}$ indicates the $i$-th element of the sequence sorted in ascending order. And the Gini Index is calculated mathematically through hard sorting:

$$\text{Gini} = 1 - \frac{2}{N} \sum_{k=1}^{N} L(k) + \frac{1}{N} \tag{5}$$

## III. PROPOSED METHOD

This section provides a comprehensive description of the $D_2$FWS-based bearing quantitative fault diagnosis method, as illustrated in Fig. 2.

### *A. Problem Setup*

In this paper, the problem of quantitative fault diagnosis is reformulated as a waveform segmentation task targeting the fault double-impulses, which directly reflect the severity of bearing damage. Let the labeled training dataset be $\{(\mathbf{x}_i^{tr}, \mathbf{y}_i^{tr})\}_{i=1}^{n_{tr}}$ and the unlabeled testing dataset be $\{\mathbf{x}_i^{te}\}_{i=1}^{n_{te}}$, where $\mathbf{x}_i \in \mathbb{R}^{m \times 1}$ and $\mathbf{y}_i \in \mathbb{R}^{m \times 1}$; $m$ denotes the number of sampling points contained in a sample. Assuming that the training and testing datasets share an identical label space, this work aims to design a waveform segmentation model that enables pixel-level label prediction for acoustic emission signals. In this way, the model can accurately identify fault double-impulses in the waveform, thereby enabling precise quantitative fault diagnosis.

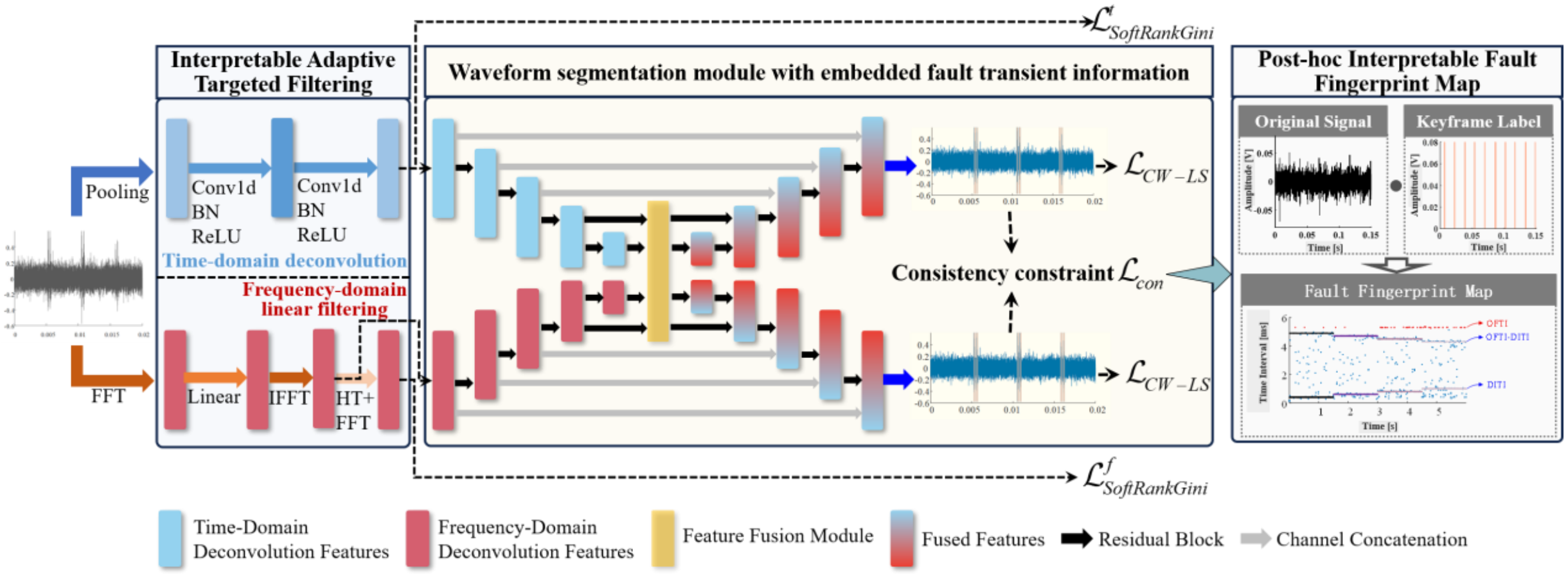

Fig. 2. Overall framework of the $D_2$FWS-based bearing quantitative fault diagnosis method.

## *B. SoftRank Gini Index*

With the primary goal of quantitatively assessing bearing damage through the extraction of dual-impulse fault features, an effective separation of fault-induced impulsive components is essential. Inspired by fault feature enhancement methods based on deconvolution theory, we propose a novel time-frequency dual deconvolution filtering module. This module comprises two complementary components: a time-domain maximum SoftRank Gini index deconvolution and a frequency-domain maximum envelope spectrum SoftRank Gini index deconvolution. Both methods are founded on the formulation of the SoftRank Gini Index, which serves as the core of the proposed framework. This section provides a detailed explanation of its design and formulation.

As outlined in Section II-A, the design logic of fault-feature-enhancing filters in traditional deconvolution methods follows a well-established framework. These deconvolution approaches can generally be classified into two main categories: those that primarily exploit the sparsity of fault-induced impulses in rotating machinery [22], such as minimum entropy deconvolution and maximum $L_2/L_1$ norm deconvolution. And those that simultaneously consider both the impulsiveness and the periodicity (or cyclostationarity) of fault signatures [23, 24], including techniques like maximum correlated kurtosis deconvolution [25] and maximum second-order cyclostationarity blind deconvolution [26]. Since the latter category of deconvolution methods incorporates the periodicity or cyclostationarity of impulsive faults in rotating machinery, they typically require prior knowledge of the fault period. However, in intelligent diagnosis scenarios involving multiple fault types, this requirement poses a significant challenge when integrating such methods with artificial intelligence-based diagnosis models, often resulting in substantial computational complexity. To solve this, the present study adopts the first category of deconvolution methods, which focus on the sparsity of fault-induced impulses, and uses a sparsity-promoting criterion as the optimization objective.

Common sparsity measures include kurtosis, the $L_2/L_1$ norm ratio, and the Hoyer measure. However, considering the sensitivity of acoustic emission signals to electromagnetic interference and the influence of random noise, these conventional sparsity metrics are easily distorted. As shown in Fig. 3, the sparsity values of noise signals can sometimes exceed those of periodic fault impulses, leading to misleading results. To mitigate this issue, the Gini Index is introduced as a more robust sparsity measure in this study [27]. Nonetheless, the non-differentiability of the Gini Index presents a major obstacle, particularly because gradient-based optimization algorithms require the loss function to be differentiable with respect to model parameters. To resolve this incompatibility, we propose the use of the differentiable SoftRank Gini index as the objective function, thereby formulating the time-domain maximum SoftRank Gini index deconvolution method and frequency-domain maximum envelope spectrum SoftRank Gini index deconvolution.

The mathematical definition of the Gini Index has been presented in Section II-B. Building on this foundation, and addressing the inherent non-differentiability of the sorting operation involved in Gini Index computation, this study draws inspiration from [28] to design a differentiable approximation, the SoftRank Gini Index, as the optimization objective. This enables effective implementation of blind deconvolution for the enhancement of sparse fault-induced features. The design of the SoftRank Gini Index involves the following three key steps.

**Soft Ranking Mechanism**: To achieve differentiability, we replace the hard sorting with a soft ranking mechanism. Specifically, for a temperature parameter $\tau>0$:

$$r_i(\tau) = 1 + \sum_{j \neq i} \sigma\left(\frac{x_j - x_i}{\tau}\right) \tag{6}$$

where $\sigma(z) = (1+e^{-z})^{-1}$ is the sigmoid function. This formulation leverages the asymptotic property:

$$\lim_{\tau \to 0^+} \sigma\left(\frac{x_j - x_i}{\tau}\right) = \begin{cases} 1 & x_j > x_i \\ 0.5 & x_j = x_i \\ 0 & x_j < x_i \end{cases} \tag{7}$$

Consequently, $\lim_{\tau \to 0^+} r_i(\tau)$ converges to the true rank position.

**Soft Assignment Operator**: To construct a differentiable sorted sequence, we introduce the soft assignment matrix $P \in \mathbb{R}^{N \times N}$.

$$P_{ik} = \frac{\exp(-|r_i - k| / \gamma)}{\sum_{m=1}^{M} \exp(-|r_i - m| / \gamma)}, \ \gamma << 1 \tag{8}$$

Due to the absolute value function is not differentiable everywhere, we improve the above formulation as follows:

$$P_{ik} = \frac{\exp(-\sqrt{(r_i - k)^2 + \varepsilon} / \gamma)}{\sum_{m=1}^{M} \exp(-\sqrt{(r_i - k)^2 + \varepsilon} / \gamma)}, \ \gamma << 1 \tag{9}$$

where $P_{ik}$ represents the probability that element $x_i$ occupies the $k$-th position, $\varepsilon$ means a minimal element. The soft-sorted sequence is then given by:

$$\tilde{x}_k = \sum_{i=1}^{N} x_i P_{ik} \tag{10}$$

**Closed-Form Lorentz Approximation**: Using the soft-sorted sequence, we define the Soft Lorentz Curve as:

$$L_{\text{soft}}(k;\tau) = \frac{1}{S_N} \sum_{i=1}^{N} x_i(\tau) \sum_{m=1}^{k} P_{im} \tag{11}$$

where $S_N = \sum_{i=1}^{N} x_i(\tau)$. Let $C_k(\tau) = \sum_{i=1}^{k} \tilde{x}_i$, and $\tilde{x}_i$ is the $i$-th element of the sequence sorted by soft ranks $r_j(\tau) = 1 + \sum_{j \neq i} \sigma\left(\frac{x_j - x_i}{\tau}\right)$. Equation (11) can be rewritten as:

$$L_{\text{soft}}(k;\tau) = \frac{C_k(\tau)}{S_N} \tag{12}$$

This formulation circumvents explicit sorting while preserving cumulative distribution semantics. Finally, the mathematical formulation of the differentiable SoftRank Gini Index can be expressed as follows:

$$\text{SoftGini}(\mathbf{x};\tau) = 1 - \frac{2}{N} \sum_{k=1}^{N} L_{\text{soft}}(k;\tau) + \frac{1}{N} \tag{13}$$

The following corollary 1 can thus be derived.

$$\lim_{\tau \to 0^+} \text{SoftGini}(\mathbf{x};\tau) = \text{Gini}(\mathbf{x}) \tag{14}$$

A detailed proof of the above-mentioned corollary and the differentiability of the SoftRank Gini Index are provided in the Appendix.

In order to further demonstrate the advantages of SR-GI in extracting periodic fault pulses from rotating machinery faults, this paper consider the sensitivity of acoustic emission signals to electromagnetic interference and the influence of random factors, we designed four synthetic signals of length 10000 to evaluate the suitability of the Gini Index (GI) and its variant (SoftRank Gini Index, SR-GI) for machinery fault assessment compared to other commonly used indicators. As shown in Fig. 3 (a), the signals include: random noise (Signal 1), random impact interference (Signal 2), electromagnetic interference noise (Signal 3), and periodic fault impulses (Signal 4). Based on these synthetic signals, we conducted a comparative analysis of five sparsity-related indicators: kurtosis, the $L_2/L_1$ norm ratio, Hoyer measure, GI and the SR-GI ($\tau$=0.0005). For ease of comparison, the values of all indicators were normalized, and the results are presented in Fig. 3 (b).

The analytical results indicate that both the SR-GI and GI attain their maximum values under cyclostationary fault-induced impulsive signals, whereas the remaining indices tend to reach their peaks in the presence of sharp electromagnetic noise. This phenomenon demonstrates that SR-GI is capable not only of effectively characterizing the sparsity attributes of fault signals, but also of exhibiting enhanced robustness against electromagnetic interference and random impulsive disturbances. These findings further substantiate the superior capability of SR-GI in identifying sparse and repetitive fault transient components, thereby providing a reliable and robust feature metric foundation for the quantitative diagnosis of bearing faults.

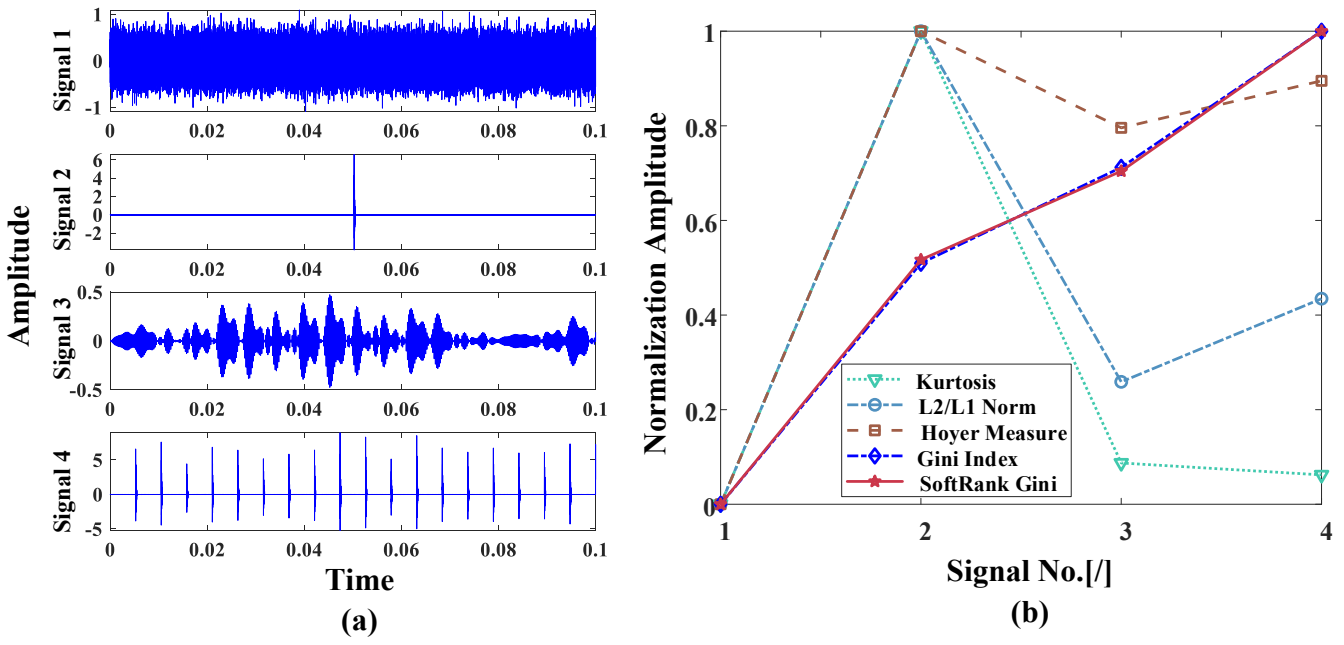

Fig. 3. (a) Four signal components; (b) signal sparsity.

Based on an understanding of the theoretical foundations of the SR-GI, we develop a time–frequency dual deconvolution filter founded on this metric, which comprises two principal components: Time-domain Maximum SR-GI Targeted Deconvolution Filter and Frequency-domain Maximum Spectrum SR-GI Targeted Linear Filter.

### *C. Time-domain Maximum SoftRank Gini Index Targeted Deconvolution Filter*

The time-domain maximum SoftRank Gini index deconvolution employs a two-layer, single-channel one-dimensional convolutional neural network as the filtering operator. A loss function designed to maximize the time domain SoftRank Gini index is used as a sparsity-promoting optimization objective, thereby realizing deconvolutional filtering.

The mathematical expression for the first convolutional layer of the time-domain deconvolutional neural network is given by:

$$\tilde{\mathbf{x}} = \text{ReLU}(\text{BN}(\text{Conv1d}(\mathbf{x}))) \tag{15}$$

where,

$$\begin{aligned}
& ConvOut = \text{Conv1d}(\mathbf{x}) = \mathbf{W}_1 * \mathbf{x} + \mathbf{b}_1 \\
& BNOut = \text{BN}(ConvOut) = \gamma \cdot \frac{ConvOut - \mu}{\sqrt{\sigma^2 + \varepsilon}} + \beta \\
& \tilde{\mathbf{x}} = \text{ReLU}(BNOut) = \max\{0, BNOut\}
\end{aligned} \tag{16}$$

Next, the mathematical expression for the second convolutional layer of the time-domain deconvolutional neural network is given as follows:

$$\mathbf{y} = \text{Sigmoid}(\text{BN}(\text{Conv1d}(\tilde{\mathbf{x}}))) \tag{17}$$

where,

$$\mathbf{y} = \text{Sigmoid}(BNOut) = \frac{1}{1 + e^{-BNOut}} \tag{18}$$

We implement a multi-layer deconvolutional filter by stacking two CNN layers in sequence. The initial CNN layer projects the input into a 16-channel feature space, while the subsequent layer collapses these channels back to a single output. Crucially, the output dimensionality is preserved identically to the input, enabling the convolutional neural network to effectively emulate traditional blind deconvolution (BD) filtering. Since these CNN layers functionally constitute the time-domain blind deconvolution operator, we adopt our proposed time-domain BD objective function, the SR-GI, as the optimization target for the deconvolution filter. Consequently, the time-domain BD loss function is formulated as follows:

$$\mathcal{L}^{t}_{SoftRankGini} = -\text{SoftGini}(\mathbf{x};\tau) \tag{19}$$

## *D. Frequency-domain Maximum Spectrum SoftRank Gini Index Targeted Linear Filter*

The time-domain maximum SoftRank Gini index deconvolution employs a two-layer, single-channel one-dimensional convolutional neural network as the filtering operator. A loss function designed to maximize the time domain SoftRank Gini index is used as a sparsity-promoting optimization objective, thereby realizing adaptive filtering.

The Frequency-domain Maximum Spectrum SoftRank Gini Index Deconvolution comprises four core components: a Fourier transform layer, a fully-connected layer, an inverse Fourier transform layer, and a Hilbert transform layer, as illustrated in Fig. 2.

First, spectral representations are extracted from the raw time-domain input through the Fourier transform layer, expressed as:

$$\mathcal{F}[k] = \sum_{n=0}^{N-1} x[n] \cdot e^{-i\frac{2\pi}{N}kn} \tag{20}$$

Leveraging the equivalence between temporal convolution and spectral multiplication, we implement blind deconvolution filtering via a fully-connected layer operating on frequency-domain components:

$$\hat{Y}[k] = \mathbf{W}_{fc} \odot \mathcal{F}[k] + \mathbf{b}_{fc} \tag{21}$$

where $\odot$ denotes element-wise multiplication.

Subsequently, the envelope spectrum of the filtered signal is derived through sequential application of the Hilbert transform and Fourier transform layers:

$$\xi[m] = \left| \mathcal{F}(\mathcal{H}\{\mathcal{F}^{-1}(\hat{Y})\})[m] \right| \tag{22}$$

By cascading these computational modules, we achieve targeted linear filtering in the spectral domain through trainable fully-connected layer parameters. To enable targeted extraction of rotating machinery fault signatures, we employ a spectrum-adapted variant of the Gini Index (the Spectrum SoftRank Gini Index), which exhibits enhanced sensitivity to sparse fault characteristics. This formulation serves as our optimization objective function for enhancing cyclostationary fault impulses, formally defined as:

$$\mathcal{L}^{f}_{SoftRankGini} = -\text{SoftGini}(\boldsymbol{\xi};\tau) \tag{23}$$

## *E. Feature Information Fusion Module*

To synergistically leverage time and frequency domain deconvolution features, this work proposes a feature information fusion module inspired by the XNet architecture introduced by Zhou et al [29]. The module processes time and frequency domain deconvolution features through parallel 3×3 convolutional layers performing upsampling/downsampling or identity mapping operations. Channel-wise concatenation subsequently integrates these dimensionally-aligned representations. A 1×1 transition convolution layer then synthesizes the fused features, exploiting complementary information from both domains to generate consolidated feature representations. This integration mitigates the intrinsic limitations of isolated domain processing by leveraging complementary advantages of time-domain and spectral-domain deconvolution features.

## *F. Waveform Segmentation Loss Function Design*

Accurately identifying the cyclostationary fault impulse features of rotating machinery is the objective of the waveform segmentation task. To this end, a class-weighted lovász-softmax (CW-LS) supervised loss function is introduced as a means of overcoming pixel-level class imbalance between fault impulses and background noise, thereby improving the accuracy of fault impulse feature recognition. In addition, an unsupervised consistency loss function is designed for the segmentation results of the dual-branch network, enabling more effective integration of the semantic information contained in the dual-branch outputs of XNet for fault impulse waveform segmentation.

### *1) Class-Weighted Lovász-Softmax Supervised Loss*

In semantic segmentation models, the most commonly used supervised loss function is the pixel-wise cross-entropy. However, this loss function has limited spatial discriminative capability and fails to address the class imbalance problem caused by the sparsity of rotating machinery fault impulses, leading to an underrepresentation of fault impulse features compared with other signal components. To overcome these challenges, we introduce a CW-LS supervised loss function [3]. The proposed CW-LS supervised loss focuses on maximizing the overlapping area between the predicted fault impulse regions and the ground-truth impulse regions, rather than merely minimizing the overall pixel-level segmentation error.

Given the predicted probability map $\mathbf{p} \in [0,1]^N$ and the ground-truth label map $\boldsymbol{y} \in \{0,1\}^N$, $\mathbf{p}_c = [p_{c1}, p_{c2}, \cdots, p_{cN}]$, $\mathbf{y}_c = [y_{c1}, y_{c2}, \cdots, y_{cN}]$, the CW-LS loss is defined as:

$$\mathcal{L}_{CW-LS} = \sum_{c=1}^{C} \omega_c \cdot \text{LovászSoftmax}(\mathbf{p}_c, \mathbf{y}_c) \tag{24}$$

where $C$ denotes the total class number ($C$=2: fault impulse vs. background), and LovászSoftmax(·) denotes the convex Lovász extension applied to the Jaccard index. The adaptive class weight $\omega_c$ is defined as:

$$\omega_c = \frac{N}{\sum_{j=1}^{N} \mathbb{I}\{y_j = c\}} \tag{25}$$

where $\mathbb{I}\{\cdot\}$ denotes the indicator function, $m_{i,c} = \begin{cases} 1-\hat{p}_{i,c}, \text{ if } y_i = c \\ \hat{p}_{i,c}, \text{ if } y_i \neq c \end{cases}$. The lovász-softmax loss for class $c$ is given by:

$$\begin{aligned} &\text{LovászSoftmax}(\mathbf{p}_c, \mathbf{y}_c) = \frac{1}{N} \sum_{i=1}^{N} m_c(\pi_k) \cdot g_k \\ &g_k = J_c(\{\pi_1, \cdots, \pi_k\}) - J_c(\{\pi_1, \cdots, \pi_{k-1}\}) \end{aligned} \tag{26}$$

where $J_c(S)$ is the intersection-over-union on set $S$. $m_i$ corresponds to the misclassification margins for each pixel. $m(\pi_k)$ is the $k$-th sample in descending order of $m$.

### *2) Waveform segmentation consistency constraint*

The waveform segmentation model with XNet as the backbone integrates features and has dual-branch waveform segmentation prediction output. It is evident that the prediction outputs of both branches result from segmenting the raw acoustic emission signal waveform, and the identified fault impulse positions should be consistent. Therefore, the prediction output results should be consistent. In view of this, this article proposes a waveform segmentation consistency unmet constraint to more accurately mine the cyclostationary impulse characteristics of rotating machinery faults.

Set $p_i^{t-dec}$ and $p_i^{f-dec}$ denote time-domain deconvolution and frequency-domain deconvolution segmentation predictions of $i$-th signal, repectively. $y_i$ denotes the ground-truth segmentation result. Its mathematical expression is as follows:

$$\mathcal{L}_{un\sup} = \mathcal{L}_{un\sup}^{t-dec}(p_i^{t-dec}, \hat{p}_i^{f-dec}) + \mathcal{L}_{un\sup}^{f-dec}(p_i^{f-dec}, \hat{p}_i^{t-dec}) \tag{27}$$

where $\hat{p}_i^{t-dec}$ and $\hat{p}_i^{f-dec}$ denote time-domain deconvolution and frequency-domain deconvolution pseudo-label generated by $p_i^{t-dec}$ and $p_i^{f-dec}$. $\mathcal{L}_{un\sup}$ denotes dice loss, $\mathcal{L}_{un\sup}(X,Y) = 1 - \frac{2|X \cap Y|}{|X|+|Y|}$.

### G. Fault fingerprint map

Fault impulse labels generated by the waveform segmentation model are dot product with the raw signal to produce a representation containing only fault-related impulse segments, with background noise removed. The average signal level (ASL) is calculated to characterize the overall signal intensity. Following denoising, a constant threshold of ASL + 11 dB is sufficient for detection.

$$ASL = \frac{1}{N}\sum_{i=1}^{N} |AE(i)| \tag{28}$$

$$ASL_{dB} = 20\log\frac{ASL}{1\mu} \tag{29}$$

where $AE(i)$ denotes the $i$-th data point of the measured AE signal, $N$ is the total signal length, $ASL$ is the signal amplitude in volts, and $ASL_{dB}$ denotes the corresponding amplitude expressed in decibels. The generated fault fingerprint map predominantly features impulse intervals as indicators of fault type and double-impulse intervals as markers of fault severity, with minimal susceptibility to outlier effects. For faults of greater prominence, the map contains fewer outliers, and the characteristic intervals appear with more pronounced peaks.

As illustrated in Fig. 4, a numerical simulation of the AE signal for an outer race fault in a bearing is presented. The original time-domain waveform is depicted in Fig. 4 (a), while Fig. 4 (b) depicts the result of multiplying the segmented waveform by the original signal. By further applying the fault fingerprint map strategy, the schematic fingerprint map in Fig. 4 (c) is obtained. The results indicate that the purple scatter points exhibit a clear clustering effect at the outer race fault time interval (OFTI), confirming the presence of a distinct fault. The red scatter points demonstrate clustering in the double-impulse time interval (DITI), which reflects fault severity, whereas the yellow points represent the clustering corresponding to the difference between the OFTI and DITI values. When hierarchical clustering of these fault features occurs, the resulting statistical pattern resembles a human fingerprint, thereby forming a unique fingerprint feature. Based on this, the DITI clustering results can be used to reveal variations in fault severity.

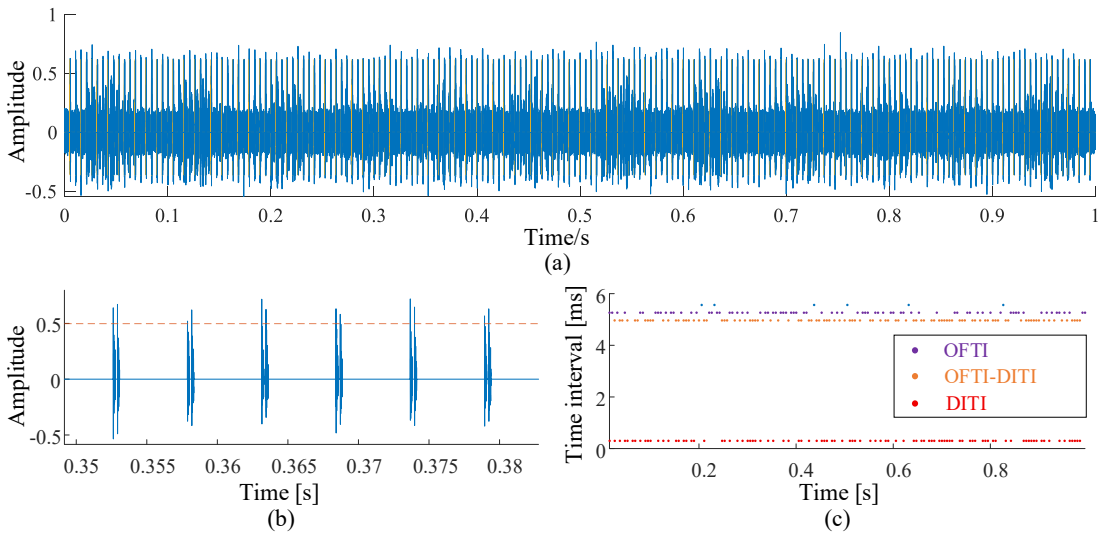

Fig. 4. Simulated AE signal by a rolling element bearing outer race fault: (a) time domain signal, (b) the dot product result of the predicted output of the original signal and waveform segmentation model, (c) its fingerprint map.

## IV. EXPERIMENTS

This section presents a comprehensive validation of the proposed method through numerical simulations and experimental tests, confirming the effectiveness of $D_2$FWS for quantitative fault diagnosis.

### A. Datasets

**Numerical Simulation Dataset**. Inspired by [21] and [30], this study constructs a simulated AE signal for a REB fault, composed of three parts: the REB fault component $x_f(t)$, the electromagnetic interference generated by a variable-frequency drive $x_e(t)$, and other ambient noise $x_n(t)$. To align with the objective of quantitative fault diagnosis, the REB fault component is modelled as two impulses, corresponding to the roller entering and exiting the damaged region, thereby simulating the fault double-impulse. The final simulation model is expressed as follows:

$$\begin{aligned}
x(t) = {} & \underbrace{A_d e^{(-2\pi\gamma f_n t)} \sin(2\pi f_d t) * \mu(t) + A_d e^{(-2\pi\gamma f_n (t+\tau))} \sin(2\pi f_d (t+\tau)) * \mu(t+\tau)}_{x_f(t)} \\
& + \underbrace{\sum_{j=1}^{f_s/f_{sf}} [A_{pl} \sin(2\pi tmf_{sf}) \cdot (1 + \sum\nolimits_{n=1}^{n_s} A_n \sin(2\pi tmf_{pl})) \cdot \sin(2\pi tmf_{sfs}) + A_{mf} \sin(2\pi tmf_{sf}) \cdot \sin(2\pi tmf_{mf})]}_{x_e(t)} + \underbrace{n(t)}_{x_n(t)}
\end{aligned} \tag{30}$$

where $A_d$ refers to the fault-induced impulse amplitude, $f_n$ denotes the natural frequency, $\gamma$ denotes the damping coefficient, $f_d = f_n\sqrt{1-\gamma^2}$, $\tau$ denotes the double-impulse time interval. The sampling and switching frequencies are indicated by $f_s$ and $f_{sf}$, respectively. The first term of $x_e(t)$ describes $n_s$ pairs of sidebands distributed at pseudo line frequency $f_{pl}$ around the carrier harmonics across the full frequency band, with the carrier harmonics suppressed as the sideband pairs form at $f_{sfs}$. The second part of $x_e(t)$ corresponds to the sidebands spaced at mains frequency $f_{mf}$ that envelop the carrier harmonics. $A_{pl}$, $A_n$ and $A_{mf}$ serve as amplitude correction coefficients for the respective spectral components. The signal-to-noise ratio for $n(t)$ is fixed at -10 dB, and complete parameter specifications are provided in TABLE I.

TABLE I
ADDITIONAL PARAMETER SPECIFICATIONS

| Parameters | $f_s$ | $f_n$ | $\gamma$ | $f_{sf}$ |
| --- | --- | --- | --- | --- |
| Value | 1000000 Hz | [25000, 47000, 71000] Hz | 0.03 | 4000 Hz |
| Parameters | $f_{pl}$ | $f_{sfs}$ | $f_{mf}$ | Outer race ballpass order |
| Value | 180 Hz | 50 Hz | 50 Hz | 6.3 |

To validate the advantages of the $D_2$FWS in quantitative bearing diagnosis, four simulated signals with different damage severities were designed. $f_s$ was fixed at 1000000 Hz. The double-impulse intervals were set to 400, 600, 800, and 1000 sampling points, corresponding to theoretical fault double-impulse time intervals of 0.4 ms, 0.6 ms, 0.8 ms, and 1.0 ms, respectively. These signals are denoted as F1, F2, F3, and F4. The training set consisted of data from F1 and F2, while the test set included non-overlapping data from F1, F2, F3, and F4, which was used to evaluate the waveform segmentation performance of the model. Each sample was normalized to a uniform length of 6000 sampling points.

**Natural Degradation Experimental Dataset.** To further validate the advantages of $D_2$FWS in quantitative fault diagnosis, an accelerated life test was performed using a bearing full-life experimental platform, illustrated in Fig. 5, to replicate the complete operating cycle under controlled conditions. AE sensors were mounted on the bearing housings to continuously monitor operational health and record signals across multiple damage stages. $f_s$ was fixed at 1000000 Hz. The test bearing is NTN 6205. It is worth noting that the test bearings were operated at a rotational speed of 30 Hz under a radial load of 10 kN, with 3-second data segments recorded every 5 minutes. The full-life experiment spanned 19 hours and 58 minutes, resulting in a total of 238 recorded samples. In this case study, 5 data items corresponding to the cumulative operating cycles from 1808190 to 1844550 were used as the training set, while 15 data items corresponding to the cycles from 1808190 to 1935450 were used as the testing set. Each sample was normalized to a length of 6000 sampling points.

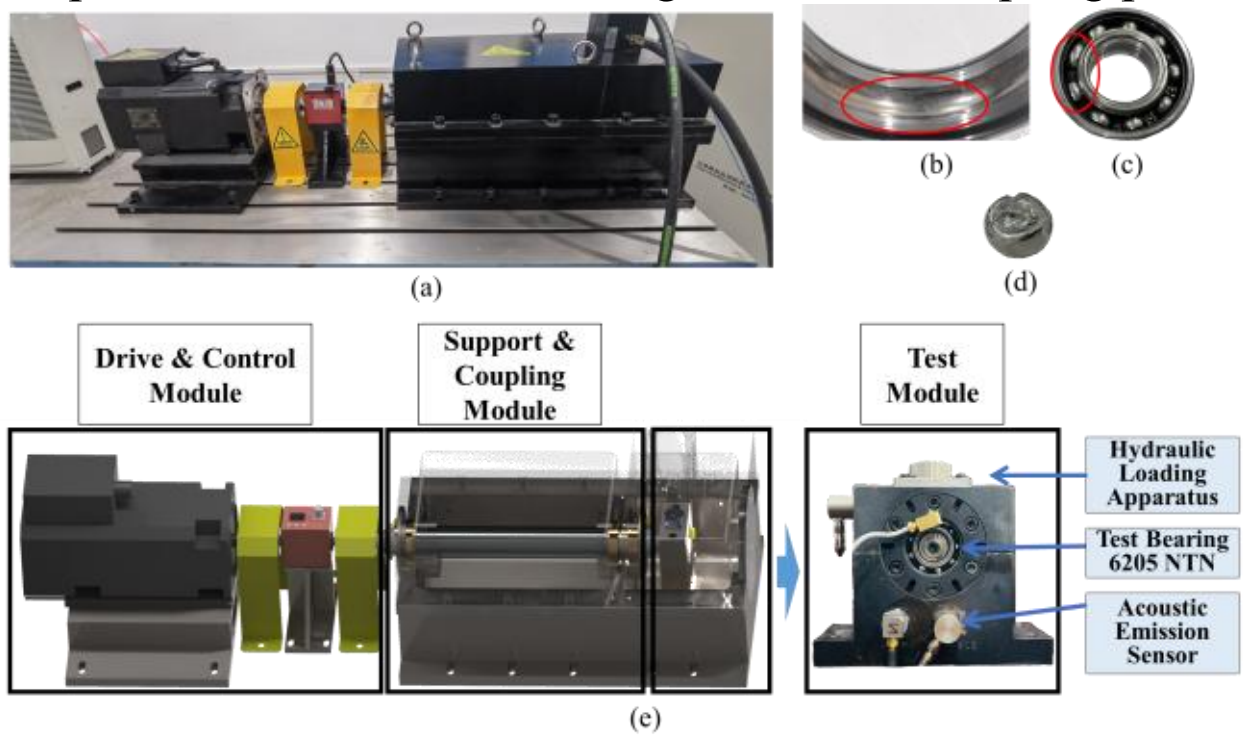

Fig. 5. (a) Physical platform for bearing full-life cycle experiment, (b) outer race pitting, (c) cage deformation, (d) roller damage, (e) schematic platform for bearing full-life cycle experiment.

## *B. Comparison Methods*

**U-Net based waveform segmentation model** (U-WSM): a classical encoder–decoder framework that captures multi-scale contextual features for segmentation [31].

**Nested U-Net based waveform segmentation model** (NU-WSM): an extension of U-Net that introduces nested skip pathways to enhance fusion across different resolutions [3].

**Context encoder network based waveform segmentation model** (CEN-WSM): a context-aware model designed to learn long-range dependencies and improve segmentation accuracy in complex signal environments [32].

**Adaptive Attention U-Net based waveform segmentation model** (AAU-WSM): a variant of U-Net incorporating attention mechanisms to selectively emphasize fault-related features while suppressing irrelevant information [33].

## *C. Evaluation Metrics*

After introducing the comparative methods, this section presents three metrics used to evaluate the performance of waveform segmentation models, namely pixel accuracy (PA), mean pixel accuracy (MPA), and frequency weighted intersection over union (FWIoU) [34]. Their mathematical definitions are given as follows:

$$\mathrm{PA} = \frac{\sum_{i=1}^{K} p_{ii}}{\sum_{i=1}^{K} \sum_{j=1}^{K} p_{ij}} \tag{31}$$

$$\mathrm{MPA} = \frac{1}{K} \sum_{i=1}^{K} \frac{p_{ii}}{\sum_{j=1}^{K} p_{ij}} \tag{32}$$

$$\mathrm{FWIoU} = \sum_{i=1}^{K} \frac{\sum_{j=1}^{K} p_{ij}}{\sum_{l=1}^{K} \sum_{j=1}^{K} p_{lj}} \cdot \frac{p_{ii}}{\sum_{j=1}^{K} p_{ij} + \sum_{j=1}^{K} p_{ji} - p_{ii}} \tag{33}$$

In the context of the waveform segmentation task presented in this paper, the fault-related impulse feature category is labeled as ‘1’, and the other signal components are labeled as ‘0’. The constant $K$ denotes the total number of categories, which is 2 in the paper. $p_{ij}$ represents the pixel ratio (or probability) of being labeled as a category $i$ and predicted as category $j$. PA refers to the proportion of all pixels correctly classified, MPA represents the average accuracy across all categories, and FWIoU denotes the weighted average IoU for each category, weighted by the pixel frequency of each class.

## *D. Implementation Details*

All waveform segmentation methods in this study were trained using the Adam optimizer with a weight decay of $1 \times 10^{-8}$. The learning rate was set to $8 \times 10^{-5}$, and the total number of epochs was 100. For the bearing fault impulse extraction scenario considered in this work, all methods were developed using the PyTorch framework and run on an NVIDIA GeForce RTX 3090 GPU. Each experiment was repeated ten times to minimize stochastic influences of the methods.

## *E. Numerical Simulation Analysis*

### *1) Segmentation accuracy*

TABLE II summarizes the waveform segmentation outcomes of the proposed TFDDF-WSM method and four baseline approaches applied to the numerical simulation dataset. The results indicate that TFDDF-WSM consistently outperforms its counterparts across all three evaluation metrics, achieving PA, MPA, and FWIoU scores of 94.22%, 88.55%, and 89.20%, respectively. Relative to the second-best model, CEN-WSM, the proposed method yields absolute gains of 3.42%, 5.43%, and 5.48% in PA, MPA, and FWIoU, respectively. In addition, the standard deviation values reported in Table II reveal that TFDDF-WSM exhibits markedly lower variability, highlighting its superior stability compared to the four competing methods.

TABLE II
SEGMENTATION PERFORMANCE (%) ON SIMULATION DATASET

| Waveform Segmentation Methods | Performance Indicators | | |
| --- | --- | --- | --- |
| | PA | MPA | FWIoU |
| U-WSM | 83.43±2.99 | 65.63±1.50 | 71.96±2.82 |
| NU-WSM | 84.26±1.29 | 66.67±1.98 | 73.02±1.12 |
| CEN-WSM | 90.80±0.96 | 83.12±1.76 | 83.72±1.18 |
| AAU-WSM | 83.97±2.33 | 70.65±1.11 | 73.52±2.45 |
| $D_2$FWS | **94.22**±0.34 | **88.55**±0.84 | **89.20**±0.54 |

### *2) Quantitative analysis of fault fingerprint map*

Fig. 6 compares the original signal (a) and its fingerprint representation (b) with the signal after waveform segmentation processing (c) and its corresponding fault fingerprint representation (d). In

Fig. 6 (d), the red scatter points represent the Outer-race Fault Time Interval (OFTI), while the scatter points enclosed by the orange translucent box denote the Double-Impulse Time Interval (DITI). The scatter points within the green translucent box correspond to the difference between the two intervals, i.e., OFTI – DITI. As shown by the orange-marked region, the DITI values enable a clear distinction among the four damage levels in the test set. In contrast, the fault fingerprint map obtained from the raw, unsegmented waveform signal shown in

Fig. 6 (b) appears highly disordered, making it difficult to differentiate between the various bearing damage severities. The comparison highlights the superiority of the proposed $D_2$FWS-based bearing quantitative fault diagnosis method over the conventional threshold-based approach, demonstrating the effectiveness and real-time capability of the proposed method from a global perspective.

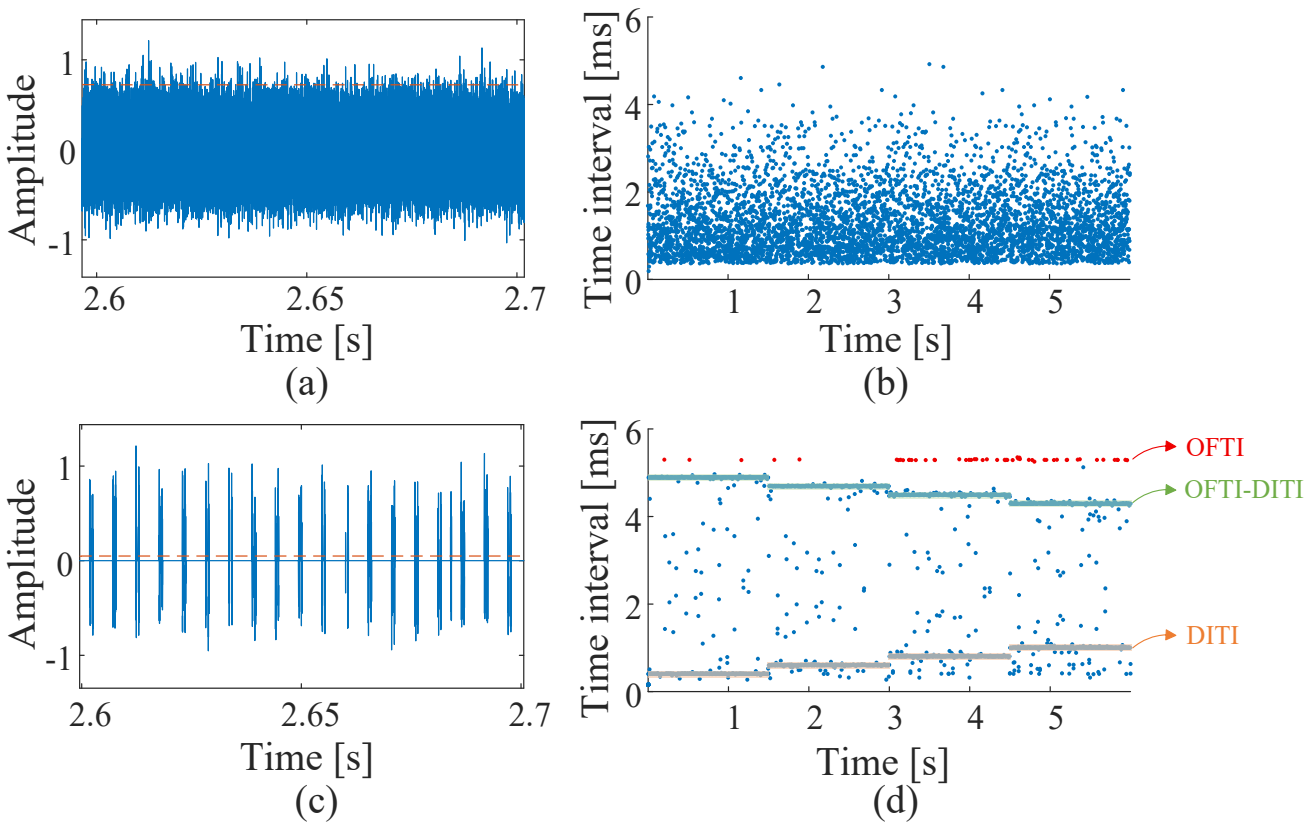

Fig. 6. (a) Raw signal without waveform segmentation processing (local perspective); (b) Fault fingerprint result of signal (a) (global perspective); (c) The signal after waveform segmentation processing (local perspective); (d) Fault fingerprint result of signal (c) (global perspective).

To further illustrate the effectiveness of $D_2$FWS in bearing quantitative fault diagnosis at the local detail level of each sample, this section presents the quantitative diagnosis results for the four test sets F1, F2, F3, and F4, as shown in Fig. 7, using box plots, scatter plots, and violin plots for a comprehensive performance evaluation. As described in Section IV-A (Numerical Simulation Dataset), the theoretical fault double-impulse time intervals corresponding to the four test sets F1, F2, F3, and F4 are 0.4 ms, 0.6 ms, 0.8 ms, and 1.0 ms, respectively. Fig. 7 clearly illustrates the predicted fault double-impulse time intervals for the four test sets, showing a high degree of consistency with the ground truth values, thereby confirming the strong quantitative diagnosis performance of the proposed method.

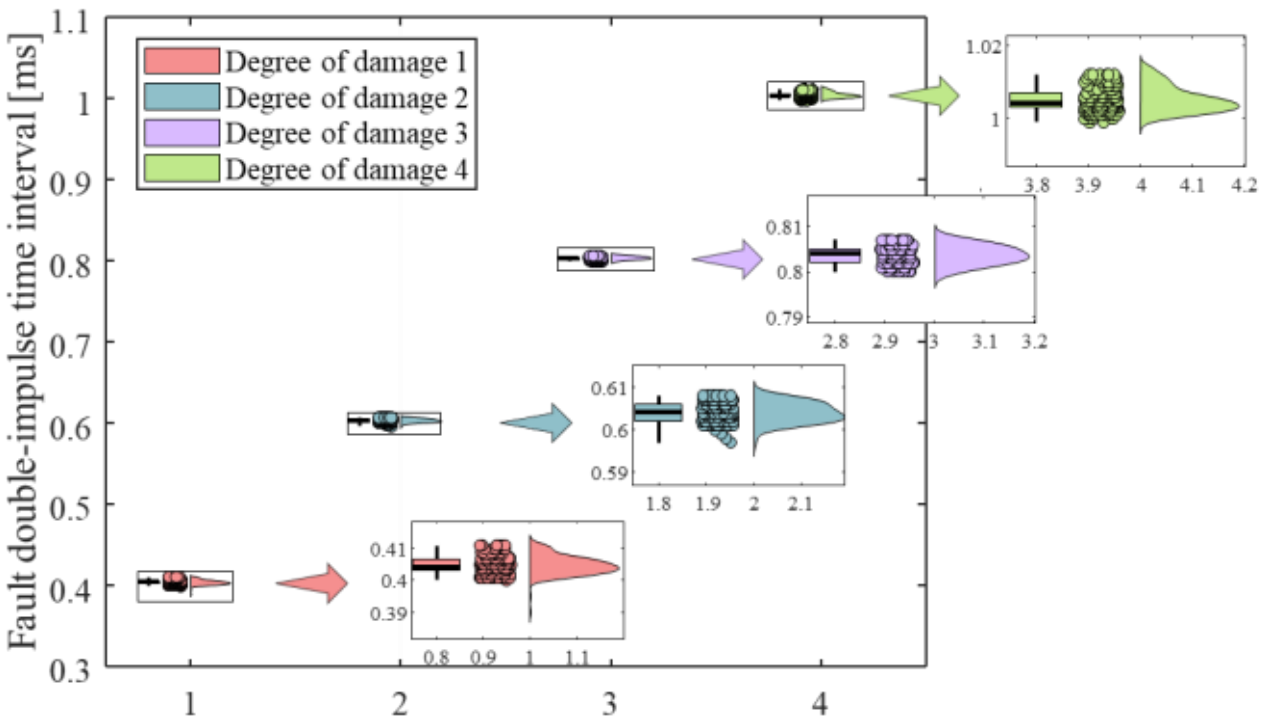

Fig. 7. Quantitative diagnosis results using data from four different levels of damage (fault double impact time interval) as the test set.

### *3) Post-hoc interpretabiilitty*

Furthermore, by comparing the predicted bearing fault double-impulse positions obtained through waveform segmentation with the ground-truth double-impulse locations in the simulated test datasets, this section demonstrates the post-hoc interpretability of the proposed $D_2$FWS method. In Fig. 8, the orange and yellow markers represent the impulses corresponding to the entry and exit of the damage region, respectively, while the blue boxes denote the waveform segmentation predictions. Notably, even under a low signal-to-noise ratio of –10 dB, the double-impulse positions in all four test sets (F1, F2, F3, and F4) can be accurately identified, thereby highlighting the advantages of the proposed method for quantitative fault diagnosis of bearings from the perspective of post-hoc interpretability.

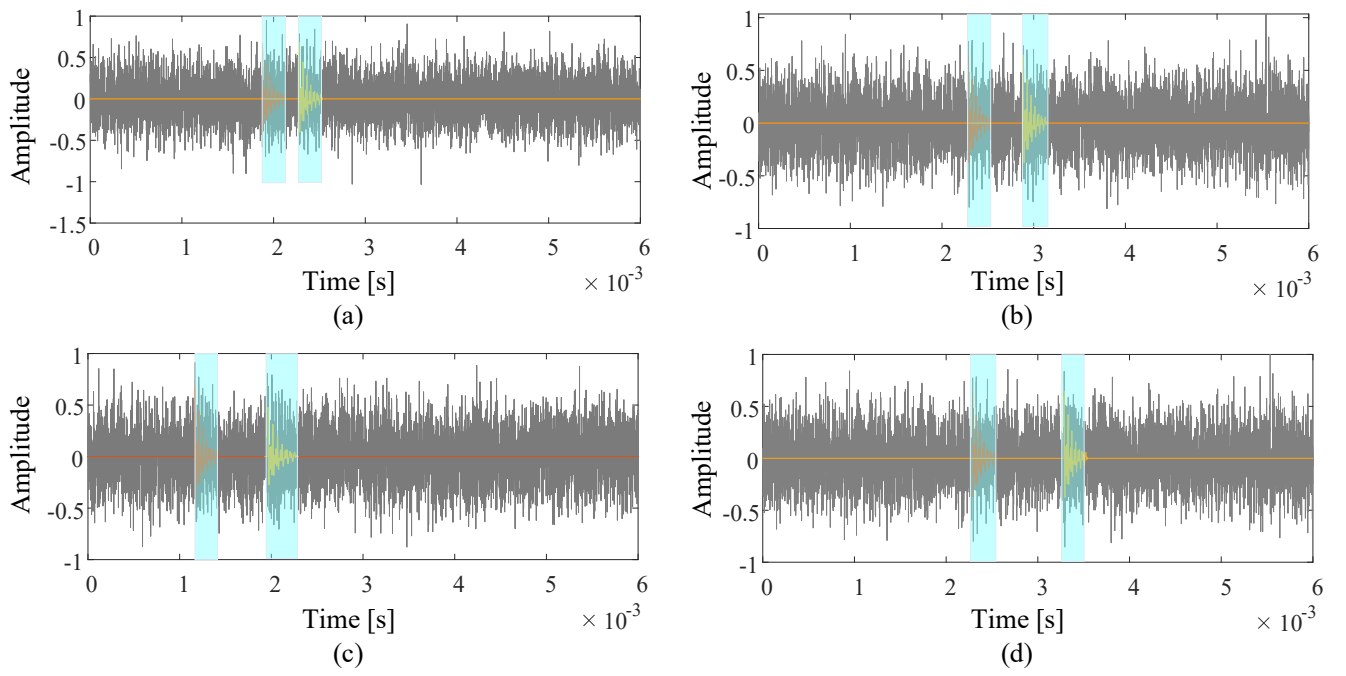

Fig. 8. Visualization of $D_2$FWS-based waveform segmentation result for (a) signal in testset F1; (b) signal in testset F2; (c) signal in testset F3; (d) signal in testset F4.

## *F. Natural Degradation Experiment Analysis*

### *1) Segmentation accuracy*

TABLE III presents the waveform segmentation results of the $D_2$FWS method and four baseline approaches on the bench-test dataset. Based on these results, three key conclusions emerge from the results: (1) The proposed $D_2$FWS achieves the best overall performance across the three waveform segmentation evaluation metrics, with PA, MPA, and FWIoU reaching 93.43%, 74.82%, and 89.10%, respectively. (2) Compared with the second-best model, NU-WSM, $D_2$FWS achieves improvements of 2.83%, 2.25%, and 2.55% in PA, MPA, and FWIoU, respectively. (3) In terms of model stability, the standard deviation results in the table indicate that $D_2$FWS exhibits relatively small fluctuations across all three metrics, outperforming the four comparison methods.

TABLE III
SEGMENTATION PERFORMANCE (%) ON NATURAL DEGRADATION EXPERIMENT DATASET

| Waveform Segmentation Methods | Performance Indicators | | |
| --- | --- | --- | --- |
| | PA | MPA | FWIoU |
| U-WSM | 89.66±3.40 | 72.45±1.99 | 84.88±3.64 |
| NU-WSM | 90.60±1.73 | 72.57±1.80 | 86.55±2.43 |
| CEN-WSM | 78.28±7.65 | 72.67±0.34 | 72.94±7.93 |
| AAU-WSM | 90.10±3.19 | 69.99±1.87 | 87.16±4.41 |
| $D_2$FWS | **93.43**±0.96 | **74.82**±0.95 | **89.10**±1.10 |

### *2) Quantitative analysis of fault fingerprint map*

Fig. 9 compares the original signal (a) and its fingerprint representation (b) with the waveform-segmented signal (c) and its corresponding fault fingerprint representation (d) from the Bench-Test dataset. This comparison highlights the advantages of the $D_2$FWS-based bearing quantitative fault diagnosis method over the conventional threshold-based approach, demonstrating the superiority of the proposed method from a global perspective. The lower band reveals a gradual increase in the fault double-impulse interval with accumulated operating cycles. Under comparable operating conditions, this increasing interval is consistent with progressive enlargement of the spall and provides an interpretable temporal indicator of fault development. Its persistence across successive measurements helps distinguish a systematic evolution trend from isolated fluctuations. These observations motivate the following local-level analysis, in which the extracted double-impulse intervals are examined in relation to the reference spall sizes.

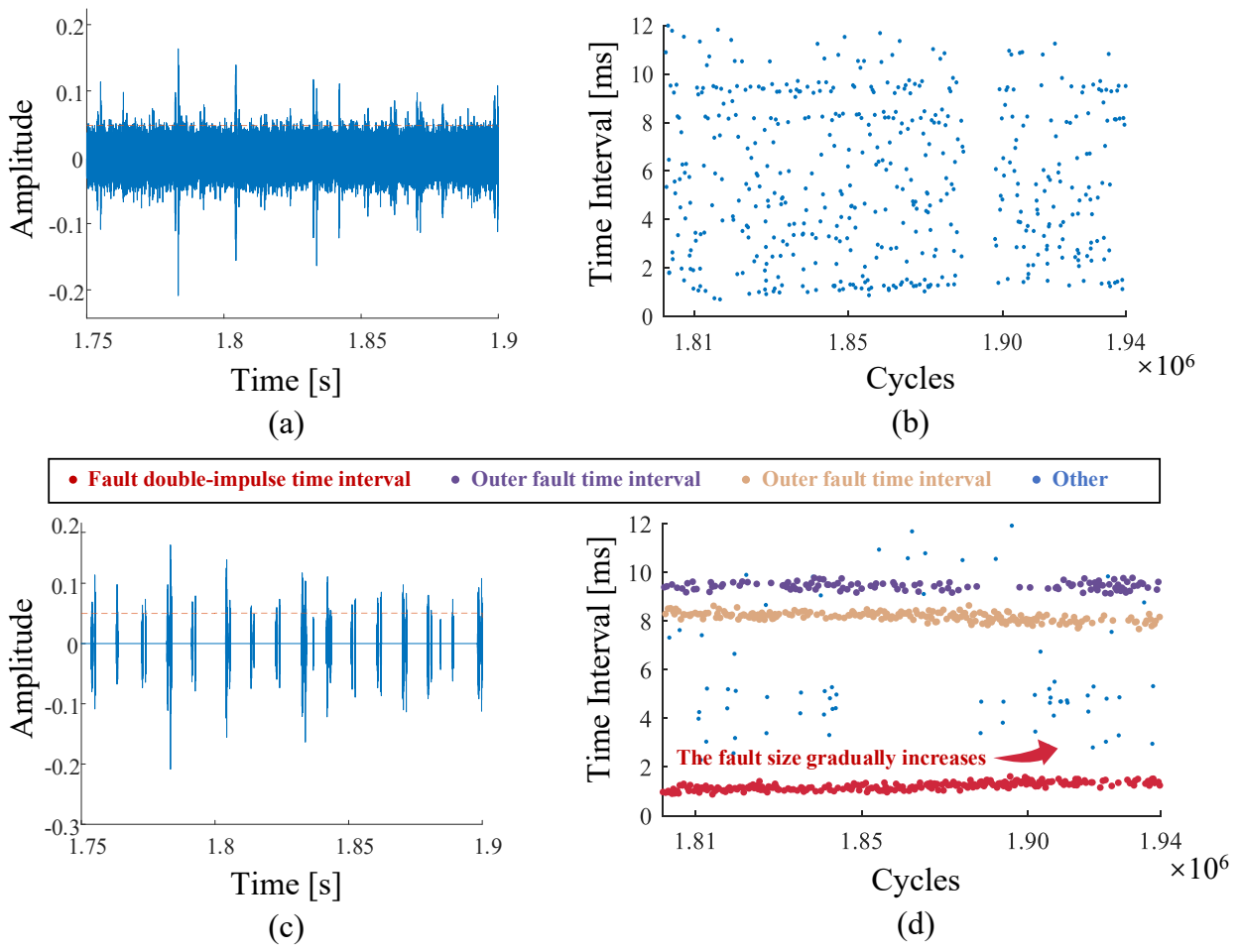

Fig. 9. (a) Raw signal without waveform segmentation processing (local perspective); (b) Fault fingerprint result of signal (a) (global perspective); (c) The signal after waveform segmentation processing (local perspective); (d) Fault fingerprint result of signal (c) (global perspective).

To further illustrate the effectiveness of $D_2$FWS for local-level quantitative fault diagnosis on the Bench-Test dataset (15 data items corresponding to cycles from 1808190 to 1935450), each data item was individually processed through fault-related frequency band selection and filtering. The fault double-impulses were manually identified, and the standard spall size of each data item was manually calculated based on the geometrical parameters of the NTN 6205 bearing. Finally, Fig. 10 (a) presents the manually (standard) quantitative diagnosis results of the 15 data items at different operating cycles in the form of box plots. Fig. 10 (b) shows the rapid quantitative diagnosis results obtained using the proposed $D_2$FWS-based bearing quantitative diagnosis method, where each box plot represents the real-time mapping relationship between bearing spall size and cumulative operating cycles based on AE double-impulse interval calculation. As shown in Fig. 10 (b), the proposed method produces quantitative diagnosis results that exhibit a high degree of consistency with the manually derived reference values in Fig. 10 (a), thereby confirming the accuracy and efficiency of the proposed $D_2$FWS-based quantitative fault diagnosis approach under natural bearing degradation experiment.

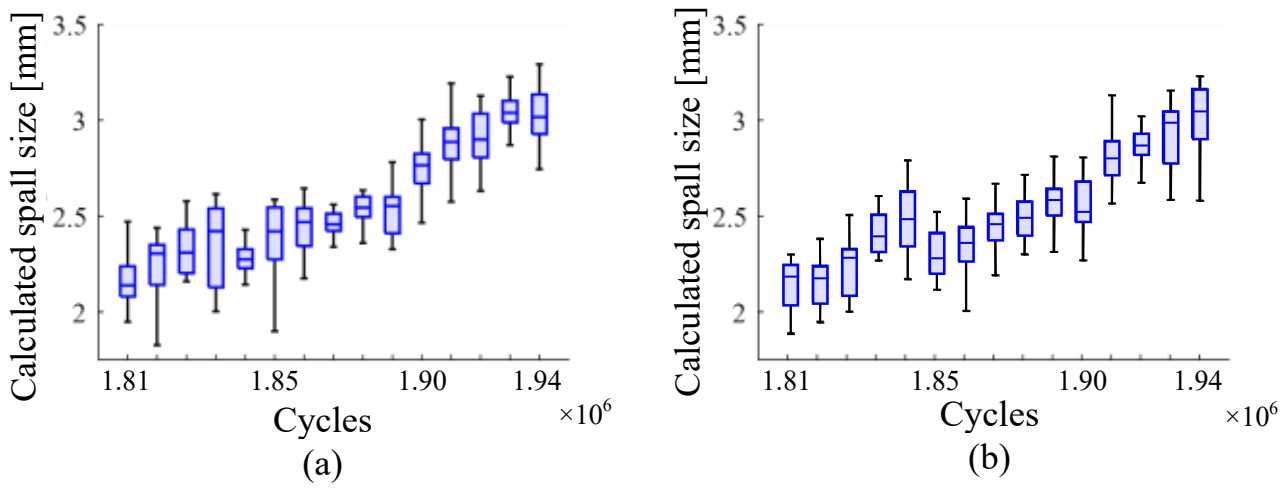

Fig. 10. (a) Mapping relationship between bearing spall size and cumulative operating cycles based on AE double-impulse interval calculation (manually analyzed, standard reference); (b) Mapping relationship between bearing spall size and cumulative operating cycles based on AE double-impulse interval calculation (proposed $D_2$FWS-based bearing quantitative diagnosis method).

### *3) Post-hoc interpretabiilitty*

To further validate the $D_2$FWS-based bearing quantitative fault diagnosis method from the perspective of post-hoc interpretability, the predicted fault double-impulse positions obtained through waveform segmentation were compared with the manually derived results obtained by expert-guided filtering of the Bench-Test dataset. The post-hoc interpretability of the $D_2$FWS method is illustrated in Fig. 11. In this figure, the grey waveform represents the original AE monitoring signal, the orange waveform denotes the expert knowledge–based manually filtered result, and the blue boxes indicate the waveform segmentation predictions. It can be observed that the $D_2$FWS-based diagnosis method accurately identifies the fault double-impulse positions. Even in cases where the double-impulse features are not clearly visible in the expert-filtered signals, the $D_2$FWS can still effectively recognize them. It is worth noting that due to environmental and electromagnetic noise leading to a low signal-to-noise ratio, certain detection errors may occur—such as the missed detection of the second impulse in Fig. 11 (a) or the false detection shown in Fig. 11 (c). Nevertheless, the overall identification accuracy of the fault double-impulses remains high. Statistical detection of AE signals over a period of time is sufficient to enable reliable quantitative fault diagnosis of bearings. This section highlights, from a post-hoc interpretability perspective, the strong diagnosis capability and robustness of the proposed method in quantitative fault analysis.

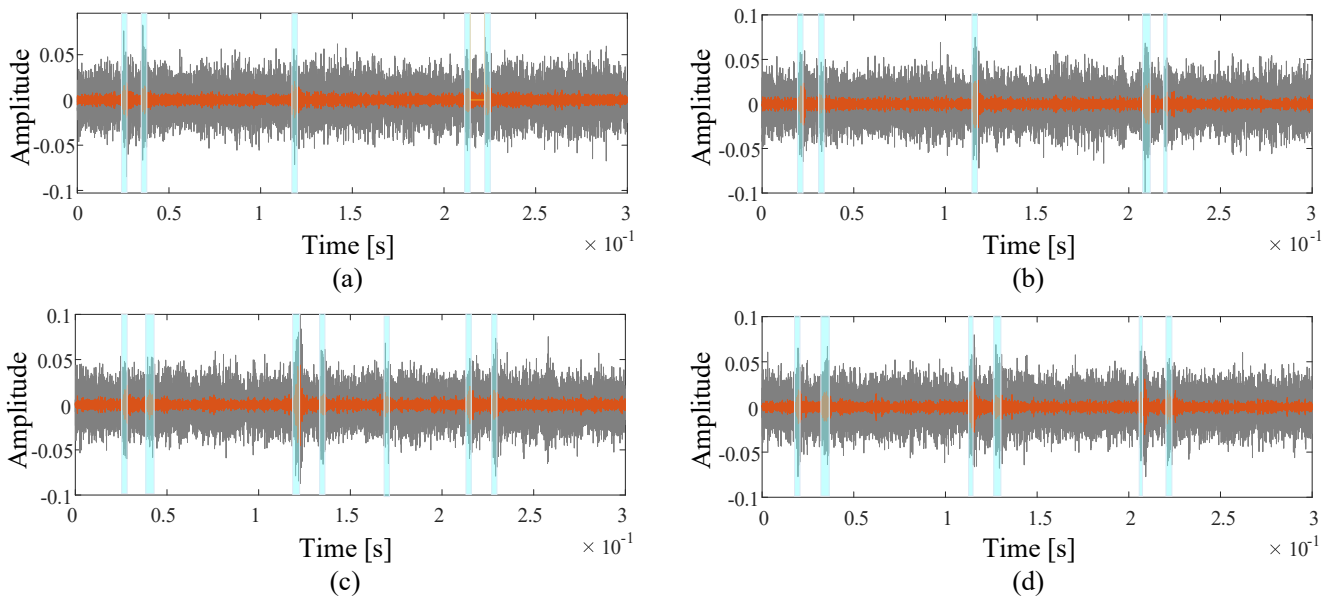

Fig. 11. Visualization of $D_2$FWS-based waveform segmentation result for (a) signal in testset corresponding to the cycle 1808190; (b) signal in testset corresponding to the cycle 1844500; (c) signal in testset corresponding to the cycle 1890000; (d) signal in testset corresponding to the cycle 1935450.

### *G. Ablation Study*

In addition to the backbone architecture, the $D_2$FWS-based quantitative fault diagnosis method mainly consists of two key components: a deconvolution module and an unsupervised loss function. Therefore, an ablation study was conducted in this subsection to investigate the individual contributions of these two components. Specifically, two variant models were developed by removing each component separately: $D_2$FWS (w/o $\mathcal{M}_{deconvolution}$), which excludes the deconvolution module, and $D_2$FWS (w/o $\mathcal{L}_{un\sup}$), which excludes the unsupervised loss function. The results of these variants, evaluated on both the Numerical Simulation and Bench-Test waveform segmentation tasks, are described in Fig. 12.

As shown in Fig. 12, removing either component from the original framework leads to a significant degradation in diagnostis performance. Overall, these findings confirm the effectiveness of the proposed method and highlight both the complementary nature and structural integrity of its architectural design.

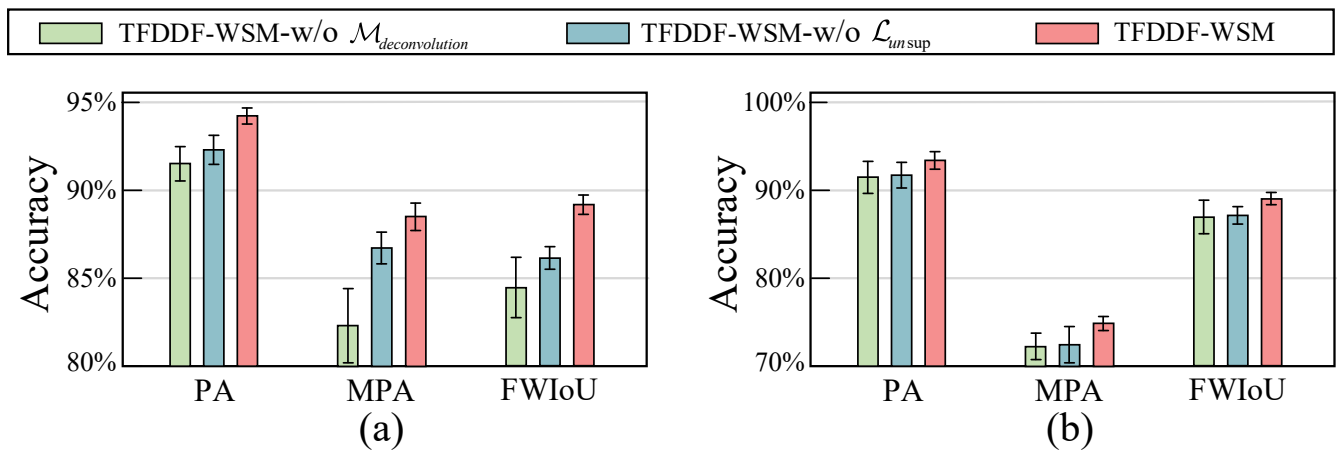

Fig. 12. Visualization of $D_2$FWS-based waveform segmentation result for (a) signal in testset corresponding to the cycle 1808190; (b) signal in testset corresponding to the cycle 1844500; (c) signal in testset corresponding to the cycle 1890000; (d) signal in testset corresponding to the cycle 1935450.

## V. CONCLUSION

This study proposed a Time–Frequency Dual Deconvolution Filtering Information Fusion–aided Waveform Segmentation Model ($D_2$FWS) for interpretable and quantitative bearing fault diagnosis using AE signals. A key innovation is the design of a differentiable SoftRank Gini index, which provides a theoretically sound criterion for enhancing fault-induced impulses. Its convergence and differentiability were rigorously demonstrated in the appendix, enabling stable and effective training of the dual-domain deconvolution modules. These modules, together with a dual-branch X-shaped segmentation network, perform adaptive feature fusion and robust waveform segmentation. Based on the segmented double-impulse events, the proposed framework constructs fault fingerprint maps, enabling quantitative estimation of bearing defect sizes and visualization of the progressive degradation process. Experimental results show that $D_2$FWS achieves superior performance on both numerical simulations (PA = 94.22%, MPA = 88.55%, FWIoU = 89.20%) and bench-test datasets (PA = 93.43%, MPA = 74.82%, FWIoU = 89.10%), while maintaining low performance variance across trials. The method also demonstrates strong interpretability, accurately identifying fault double-impulse positions under low SNR conditions and producing fault fingerprint maps that closely align with manual spall-size measurements. In summary, $D_2$FWS-based quantitative fault diagnosis method combines theoretical rigor with practical effectiveness, providing a robust, interpretable, and quantitative framework for continuous bearing health assessment.

# Supplementary Information
# Dual Deconvolution Filtering-aided Waveform Segmentation for Quantitative Fault Diagnosis

Hao Li, Zongyang Liu, Meng Liu, Jinyang Jiao, *Member, IEEE,* Ke Feng, *Senior Member, IEEE*, and Qing Ni

## APPENDIX

### *A. Proof of Corollary 1*

**Corollary 1** (Convergence). Let $\mathbf{x} = [x_1, x_2, \cdots, x_N] \in \mathbb{R}^N$ be a sequence of distinct real numbers.

Define Standard Gini:

$$\text{Gini} = 1 - \frac{2}{N} \sum_{k=1}^{N} L(k) + \frac{1}{N} \tag{1}$$

where $L(k) = \dfrac{\sum_{i=1}^{k} x_{(i)}}{\sum_{i=1}^{N} x_i}$, and $x_{(1)} \leq x_{(2)} \leq \cdots \leq x_{(N)}$ is the ordered sequence.

Define SoftRank Gini:

$$\text{SoftGini}(\tau) = 1 - \frac{2}{N} \sum_{k=1}^{N} L_{\text{soft}}(k;\tau) + \frac{1}{N} \tag{2}$$

where $L_{\text{soft}}(k;\tau) = \dfrac{C_k(\tau)}{S_N}$ with $C_k(\tau) = \sum_{i=1}^{k} \tilde{x}_i$, and $\tilde{x}_i$ being the $i$-th element of the sequence sorted by soft ranks $r_j(\tau) = 1 + \sum_{j \neq i} \sigma\left(\dfrac{x_j - x_i}{\tau}\right)$.

Then,

$$\lim_{\tau \to 0^+} \text{SoftGini}(\tau) = \text{Gini} \tag{3}$$

***Proof.*** We establish convergence in three steps.

1) Pointwise convergence of soft ranks.

For each $i$, consider the soft rank:

$$r_i(\tau) = 1 + \sum_{j \neq i} \sigma\left(\frac{x_j - x_i}{\tau}\right) \tag{4}$$

As $\tau \to 0^+$,

$$\lim_{\tau \to 0^+} \sigma\left(\frac{x_j - x_i}{\tau}\right) \to \begin{cases} 1 & x_j > x_i \\ 0 & x_j < x_i \end{cases} \tag{5}$$

Since the sigmoid function converges to the Heaviside step function. Therefore,

$$\lim_{\tau \to 0^+} r_i(\tau) = 1 + \#\{j : x_j > x_i\} =: r_i^* \tag{6}$$

Note that $r_i^*$ is exactly the rank of $x_i$ in the sequence (with rank 1 being the smallest and rank $N$ the largest). By the distinctness assumption, the ranks are unique.

2) Convergence of sorted sequence.

The soft-sorted sequence $\tilde{\mathbf{x}}(\tau)$ is obtained by permuting $\mathbf{x}$ according to the ordering of $r_i(\tau)$. Since as $\tau \to 0^+$, $r_i(\tau) \to r_i^*$ which are distinct, there exists $\delta > 0$ such that for all $0 < \tau < \delta$, the ordering of $r_i(\tau)$ is the same as that of $r_i^*$. Therefore, for sufficiently small $\tau$, $\tilde{x}_i = x_{(i)}$ for all $i$. Hence,

$$\lim_{\tau \to 0^+} \tilde{x}_i(\tau) = x_{(i)}, i = 1, 2, \cdots, N \tag{7}$$

3) Convergence of Gini.

For each $k$,

$$\lim_{\tau \to 0^+} C_k(\tau) = \lim_{\tau \to 0^+} \sum_{i=1}^{k} \tilde{x}_i(\tau) = \sum_{i=1}^{k} x_{(i)} \tag{8}$$

Therefore,

$$\lim_{\tau \to 0^+} L_{\text{soft}}(k;\tau) = \frac{\sum_{i=1}^{k} x_{(i)}}{\sum_{i=1}^{N} x_i} = L(k) \tag{9}$$

Then,

$$\lim_{\tau \to 0^+} \sum_{k=1}^{N} L_{\text{soft}}(k;\tau) = \sum_{k=1}^{N} L(k) \tag{10}$$

Because the convergence is uniform on a finite set. It follows that:

$$\begin{aligned} &\lim_{\tau \to 0^+} \text{SoftGini}(\tau) = \lim_{\tau \to 0^+} (1 - \frac{2}{N} \sum_{k=1}^{N} L_{\text{soft}}(k;\tau) + \frac{1}{N}) \\ &= 1 - \frac{2}{N} \sum_{k=1}^{N} L(k) + \frac{1}{N} = \text{Gini} \end{aligned} \tag{11}$$

## *B. Proof of Differentiability*

**Theorem 1 (Differentiability).** For a fixed $\tau>0$, the SoftRank Gini index SoftGini($\tau$) is continuously differentiable ($\mathcal{C}^1$) with respect to $x_i$ for all $i=1,\ldots,N$.

***Proof.*** We use the following construction. The entire computation of SoftGini($\tau$) can be broken down into a composition of differentiable operations when $\tau>0$. We trace the computation graph:

1) Rank Differentiability:

$$r_i(\tau) = 1 + \sum_{j \neq i} \sigma\left(\frac{x_j - x_i}{\tau}\right) \tag{12}$$

Partial derivatives exist and are continuous:

$$\frac{\partial r_i}{\partial x_k} = \begin{cases} -\dfrac{1}{\tau} \sum\limits_{j \neq i} \sigma'\left(\dfrac{x_j - x_i}{\tau}\right) & k = i \\ \dfrac{1}{\tau} \sigma'\left(\dfrac{x_k - x_i}{\tau}\right) & k = i \end{cases} \tag{13}$$

where $\sigma'(z)=\sigma(z)(1-\sigma(z))$ is analytic and bounded: $0<\sigma'(z)\leq 1/4$.

2) Smooth Assignment Mapping:

Let $\gamma \ll 1$ be a smoothing parameter. The position probability:

$$P_{ik} = \frac{\exp(-\sqrt{(r_i - k)^2 + \varepsilon} / \gamma)}{\sum_{m=1}^{M} \exp(-\sqrt{(r_i - k)^2 + \varepsilon} / \gamma)}, \gamma \ll 1 \tag{14}$$

Let $\beta = 1/\gamma, \beta \gg 1$, $d(r_i, k) = \sqrt{(r_i - k)^2 + \varepsilon}$, the above formulation can be rewritten as:

$$P_{ik} = \frac{\exp(-\beta d(r_i, k))}{\sum_{m=1}^{M} \exp(-\beta d(r_i, k))} \tag{15}$$

where $\varepsilon > 0$ ensures smoothness. The distance $d(u,v)$ is $\mathcal{C}^\infty$ since $\nabla d(u,v)$ is defined for all $u, v \in \mathbb{R}$.

$$\nabla d(u,v) = \left( \frac{u - v}{\sqrt{(u - v)^2 + \varepsilon}}, \frac{v - u}{\sqrt{(u - v)^2 + \varepsilon}} \right) \tag{16}$$

3) Differentiable Lorentz Approximation:

The soft Lorentz curve:

$$L_{\text{soft}}(k; \tau) = \frac{1}{S_N} \sum_{i=1}^{N} x_i \sum_{m=1}^{k} P_{im} \tag{17}$$

where $S_N = \sum_{i=1}^{N} x_i$. The partial derivative is:

$$\frac{\partial L_{\text{soft}}}{\partial x_j} = \frac{1}{S_N^2} \left[ \begin{array}{l} S_N \left( \sum_{m=1}^{k} P_{jm} + \sum_{i=1}^{N} x_i \dfrac{\partial}{\partial x_j} \sum_{m=1}^{k} P_{im} \right) \\ - \dfrac{\partial S_N}{\partial x_j} \sum_{i=1}^{N} x_i \dfrac{\partial}{\partial x_j} \sum_{m=1}^{k} P_{im} \end{array} \right] \tag{18}$$

All components are continuous when $\tau>0$ and $\varepsilon>0$.

4) Final Composition:

The complete expression:

$$\text{SoftGini}(\tau) = 1 + \frac{1}{N} - \frac{2}{N \bullet S_N} \sum_{k=1}^{N} \sum_{m=1}^{k} \sum_{i=1}^{N} x_i P_{im} \tag{19}$$

The entire expression is a composition of differentiable functions. The derivatives are continuous because: The sigmoid $\sigma$ and its derivatives are continuous; The smooth absolute value approximation is continuous; All operations are finite sums and products. Hence, SoftGini($\tau$) is continuously differentiable.